\documentclass[10pt,twocolumn,letterpaper]{article}

\usepackage[pagenumbers]{cvpr} 

\usepackage{booktabs}
\usepackage{multirow}
\usepackage{xspace}
\usepackage{algorithm}
\usepackage{algpseudocode}

\usepackage{cuted} 

\usepackage{currfile} 

\usepackage{caption} 
\definecolor{cvprblue}{rgb}{0.21,0.49,0.74}
\usepackage[pagebackref,breaklinks,colorlinks,allcolors=cvprblue]{hyperref}

\def\confName{CVPR}
\def\confYear{2027}

\title{Physical-Action Distillation: Learning VLA Policies from \\ Heterogeneous Black-Box Teachers}

\author{Linglin Jing$^{1}$, Junpan Wu$^{1}$, Yuki Huang$^{1}$, Bin Hu$^{1}$, Jun Yang$^{1}$\\
$^{1}$NVIDIA,
\\
{\tt\small linglinj@nvidia.com}
}

\usepackage{xspace}
\newcommand{\method}{PAD\xspace}

\usepackage{amsmath,amssymb,amsthm}

\begin{document}
\maketitle
\begin{abstract}

Specialist robot policies often outperform generalist vision-language-action (VLA) models on hard tasks, which makes distilling them back into the generalist attractive. 
A common approach is on-policy distillation, and recent methods for VLAs supervise the student with the teacher's internal outputs, such as action-token distributions or flow-matching velocities.
This requires white-box access to a teacher whose outputs have the same form as the student's, which excludes teachers from other model families or without a velocity field.
It also requires both policies to share one action normalization or a white-box transport between their flows, which does not hold even for two public $\pi_{0.5}$ checkpoints fine-tuned on the same benchmark.
To remove both constraints, we propose Physical-Action Distillation (\method), which treats the teacher purely as a black-box source of physical actions.
\method queries the teacher only for the actions it would execute at states visited by mixed teacher--student rollouts, normalizes these actions with the student's own statistics, and uses them as targets for the student's native flow-matching loss, so the training target is independent of the teacher's normalization, architecture and action chunking.
Training jointly on general-skill demonstrations preserves the student's existing capabilities.
On LIBERO-Long, \method raises a $\pi_{0.5}$ student that has never seen a LIBERO-Long demonstration from 0.2\% to 91.9\%, close to its 93.8\% teacher, and loses only 4 points under mismatched normalization, whereas velocity distillation loses 11 even with a static affine adapter.
The same recipe distills $\pi_0$, GR00T N1.5, RL-refined and OpenVLA-OFT teachers without modifying the teachers.

\end{abstract}    
\section{Introduction}
\label{sec:intro}

\begin{figure}[!t]
\centering
\includegraphics[width=\linewidth]{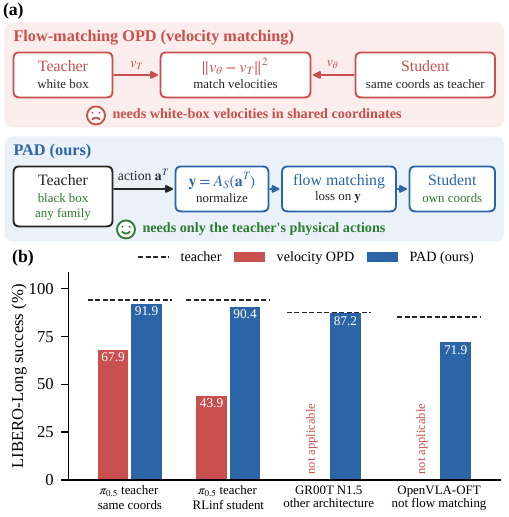}
\caption{(a)~Flow-matching on-policy distillation (OPD) matches the student's velocity $v_\theta$ to the teacher's velocity $v_T$, which requires a white-box teacher whose actions live in the student's coordinates or are mapped by an explicit flow transport. \method treats the teacher, of any model family, as a black box and needs only its physical actions $\mathbf{a}^T$: it normalizes them with the student's own statistics, $\mathbf{y}=A_S(\mathbf{a}^T)$, and trains the student with its flow-matching loss on $\mathbf{y}$. (b)~LIBERO-Long success of the vanilla $\pi_{0.5}$ student, which has never seen a LIBERO-Long demonstration (0.2\%), and of the RLinf student (44.0\%). Dashed lines: teacher. When the student's normalization differs from the teacher's (up to $14.7\times$ on a rotation dimension), velocity distillation uses a static affine coordinate map (0.0\% without it). Velocity distillation does not apply to GR00T N1.5 or OpenVLA-OFT (\cref{sec:velocity}).}
\label{fig:teaser}
\end{figure}

Specialist robot policies, fine-tuned or refined with reinforcement learning on a narrow set of tasks, often outperform generalist vision-language-action (VLA) models on these tasks, which makes transferring their skills back into the generalist attractive.
On-policy distillation (OPD)~\cite{ross2011dagger,agarwal2024gkd} is a natural tool for this transfer: the specialist teacher labels the states that the generalist student visits, so supervision covers the states the student actually encounters and mitigates the compounding errors of training only on teacher trajectories~\cite{ross2011dagger}.
OPD is now standard in LLM post-training~\cite{agarwal2024gkd,gu2024minillm}, and recent works have extended it to VLAs.
VLA-OPD~\cite{vlaopd2026} matches the teacher's action-token distributions with a reverse-KL objective; Multi-Teacher OPD~\cite{multiteacheropd2026} and VLA-MOPD~\cite{vlamopd2026} supervise the velocity field of flow-matching students along their own action-generation trajectories; and REPAIR~\cite{repair2026} fits critic-weighted actions of RL specialists with the VLA's flow-matching loss.

Despite their differences, these methods require the teacher and the student to share the same action representation.
Token distributions, velocity fields and even action targets are exchanged as normalized quantities, whose meaning depends on the model's architecture and on the normalization statistics computed from its training data.
As a result, distillation is restricted to closely related models: even two public $\pi_{0.5}$ checkpoints fine-tuned on the same benchmark can disagree on what a normalized action means, and a teacher from another model family, such as a policy that predicts discretized action tokens and has no velocity field~\cite{kim2025oft,rlinf2025}, cannot be used at all.

To remove this limitation, we propose Physical-Action Distillation (\method), which distills the one quantity that policies acting through the same controller share: the physical action they execute.
At states visited by mixed teacher--student rollouts, \method queries the teacher as a black box for a physical action chunk, normalizes it with the student's own statistics, and trains the student with its native flow-matching objective (\cref{fig:teaser}a), together with rehearsal on general-skill demonstrations that preserves the generalist's existing skills.
The training target therefore does not depend on the teacher's action representation, and the physical-action distribution at its optimum does not depend on the student's normalization (\cref{sec:method}).
Because the label at a state does not depend on which policy acts, the rollout policy only determines which states are labeled: teacher execution helps while the student cannot yet imitate the teacher, and student execution helps when test states differ from training states.

On LIBERO-Long (\cref{fig:teaser}b), \method raises a $\pi_{0.5}$ student from 0.2\% to 91.9\%, close to its 93.8\% teacher, versus 67.9\% for velocity distillation in shared coordinates, and under mismatched normalization it drops only to 87.9\%, versus 57.2\% for velocity distillation with a static affine adapter.
On a public $\pi_{0.5}$ checkpoint, it improves LIBERO-Long from 44.0\% to 90.4\% and LIBERO-Plus~\cite{liberoplus2025} from 12.7\% to 56.4\% (velocity distillation: 43.9\% and 10.5\%), and it distills $\pi_0$, GR00T N1.5, RL-refined and OpenVLA-OFT teachers without modifying them.

Our contributions are as follows.
\begin{itemize}
\item
We show that a VLA's action normalization acts as a coordinate system for its internal outputs, so that distilling these outputs requires teacher and student to share coordinates or a white-box coordinate transport, and publicly released checkpoints, even of the same model, need not share coordinates.
\item
We propose \method, a teacher-agnostic distillation method that supervises the student with the physical actions of a black-box teacher, which allows publicly released specialists of different architectures, action chunkings and normalizations to serve as teachers with only temporal chunk alignment, without retraining the teachers or aligning their internal representations.
\item
We validate \method on LIBERO and LIBERO-Plus with five types of publicly released teachers, including a token-based policy without a velocity field, and use a controlled normalization study to isolate the effect of coordinate mismatch.
\end{itemize}
\section{Related Work}
\label{sec:related}

\begin{figure*}[t]
  \centering
  \includegraphics[width=\linewidth]{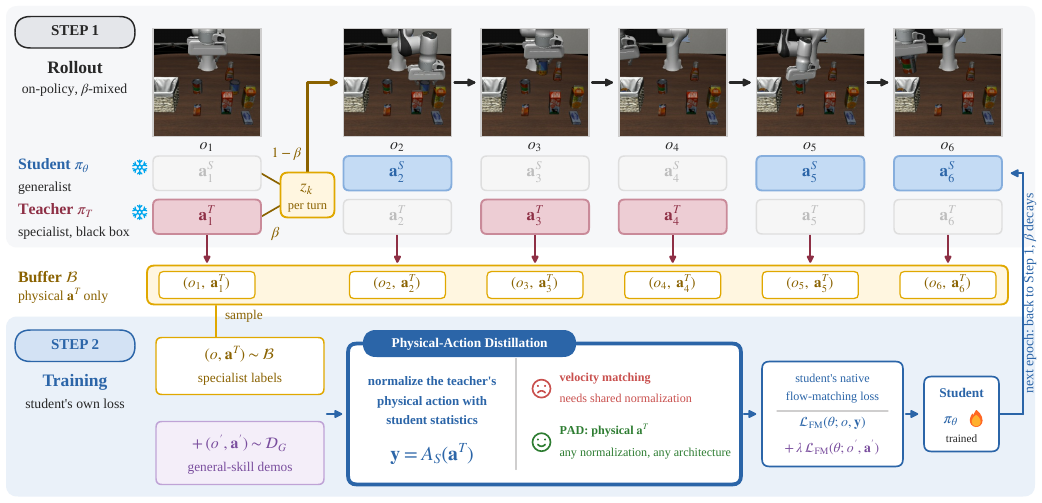}
  \caption{Overview of \method.
  Step~1 (rollout): at every turn $k$, the student $\pi_\theta$ and the black-box teacher $\pi_T$ both propose an action chunk for $o_k$, and a switch $z_k$ executes the teacher's chunk with probability $\beta$ and the student's otherwise (highlighted); either way, the buffer $\mathcal{B}$ stores only the teacher's physical chunk $\mathbf{a}^T_k$.
  Step~2 (training): the student normalizes $\mathbf{a}^T$ with its own statistics, $\mathbf{y}=A_S(\mathbf{a}^T)$, and minimizes its flow-matching loss on samples from $\mathcal{B}$ and general-skill demonstrations $(o',\mathbf{a}')\sim\mathcal{D}_G$.}
  \label{fig:method}
\end{figure*}

\subsection{Vision-language-action models}
VLAs extend pretrained vision-language models with an action output~\cite{brohan2023rt2,kim2024openvla}.
They differ widely in how actions are produced: early models discretize each action dimension into tokens~\cite{brohan2023rt2,kim2024openvla}, FAST compresses action chunks with a frequency-domain tokenizer~\cite{pertsch2025fast}, OpenVLA-OFT regresses continuous action chunks with parallel decoding~\cite{kim2025oft}, and $\pi_0$~\cite{black2024pi0}, $\pi_{0.5}$~\cite{intelligence2025pi05} and GR00T~\cite{nvidia2025gr00t} generate action chunks with a flow-matching~\cite{lipman2023flow} action expert.
More recently, Cosmos Policy~\cite{kim2026cosmospolicy} builds a policy on a pretrained video generation model instead of a vision-language model, further broadening the range of model families.
Most of these models predict actions in a normalized space defined by per-dimension dataset statistics, such as quantiles or mean and standard deviation, and these statistics are usually treated as a preprocessing detail of each checkpoint.
In this work, we view them as the action coordinates of a policy, which must be accounted for whenever one policy is distilled into another.

\subsection{Teacher--student distillation for VLAs}
RLDG~\cite{xu2024rldg} fine-tunes a generalist on rollouts of task-specific RL experts, and PLD~\cite{xiao2025pld} distills recovery trajectories collected by residual RL specialists that take over from the generalist.
On-policy distillation (OPD) instead queries the teacher at the states the student visits~\cite{ross2011dagger}; for language models, it matches the teacher's token distribution with forward, reverse or generalized divergences~\cite{agarwal2024gkd,gu2024minillm}, which presupposes a shared vocabulary, a requirement relaxed by cross-tokenizer methods~\cite{boizard2024uld}.
VLA-OPD~\cite{vlaopd2026} transfers this recipe to token-based VLAs with a reverse-KL objective, which requires teacher and student to share an action tokenizer.
For flow-matching VLAs, Multi-Teacher OPD~\cite{multiteacheropd2026} consolidates domain specialists by matching teacher velocities along the student's action-generation trajectories, training the student with each teacher's normalization statistics.
VLA-MOPD~\cite{vlamopd2026} applies velocity-based OPD to consolidate multi-task VLA policies, and FastOPD~\cite{fastopd2026} combines teacher velocity targets with a self-consistency objective to obtain a few-step student.
These methods use the teacher's velocity field as the target, which requires white-box access to a flow-matching teacher whose outputs are expressed in the student's coordinates.
REPAIR~\cite{repair2026} supervises a flow-matching VLA with critic-weighted actions of RL specialists that share the VLA's action coordinates.
\method also supervises the student with teacher actions, but treats the teacher as a black box that may differ from the student in architecture, action chunking and normalization, which makes it the action-space counterpart of cross-tokenizer distillation.
\section{Method}
\label{sec:method}

Our goal is to distill a black-box teacher into a flow-matching VLA student that may differ from the teacher in architecture, action chunking or normalization, while preserving the student's skills on other tasks.
After reviewing flow-matching VLAs and on-policy distillation (\cref{sec:prelim}), we show that the normalization statistics of a VLA act as action coordinates on which velocity matching depends (\cref{sec:velocity}), which motivates \method (\cref{sec:pad}), its mixed teacher--student rollouts (\cref{sec:rollouts}) and its rehearsal on general-skill demonstrations (\cref{sec:rehearsal}).

\subsection{Preliminaries}
\label{sec:prelim}

\paragraph{Flow-matching VLAs.}
A policy maps an observation $o$, consisting of camera images, proprioception and a language instruction, to a chunk of $H$ physical actions $\mathbf a\in\mathbb R^{H\times d}$, which is executed before the next observation is received.
A flow-matching VLA instead generates a normalized chunk $\tilde{\mathbf a}\in\mathbb R^{H\times d}$ by integrating a learned velocity field $v_\theta(\mathbf x_\tau,\tau,o)$ from $\mathbf x_0\sim\mathcal N(0,I)$ at $\tau{=}0$ to $\tau{=}1$, and executes $\mathbf a=A^{-1}(\tilde{\mathbf a})$, where $A$ is a fixed normalization map computed from statistics of its training data (\cref{sec:velocity}).
It is trained with conditional flow matching~\cite{lipman2023flow} on demonstrations $(o,\mathbf a)$:
\begin{equation}
\mathcal L_{\mathrm{FM}}(\theta;o,\mathbf a)=\mathbb E_{\tau,\epsilon}\big\|v_\theta(\mathbf x_\tau,\tau,o)-(A(\mathbf a)-\epsilon)\big\|^2,
\label{eq:fm}
\end{equation}
with $\mathbf x_\tau=\tau A(\mathbf a)+(1-\tau)\epsilon$ and $\epsilon\sim\mathcal N(0,I)$.

\paragraph{On-policy distillation.}
A teacher $\pi_T$ solves a set of target tasks on which a pretrained flow-matching VLA student $\pi_\theta$ performs poorly.
On-policy distillation collects rollouts in the target tasks and trains the student towards the teacher at the visited states,
\begin{equation}
\min_\theta\ \mathbb E_{o\sim\rho}\,\ell\big(\pi_\theta(\cdot\mid o),\pi_T(\cdot\mid o)\big),
\label{eq:opd}
\end{equation}
where $\rho$ is the state distribution of the rollouts and $\ell$ measures the discrepancy between the two policies.
The rollouts can be collected by the student alone or by a mixture of the two policies, as in DAgger~\cite{ross2011dagger}.
Existing methods instantiate $\ell$ with token-level divergences~\cite{agarwal2024gkd,vlaopd2026} or velocity regression~\cite{vlamopd2026,multiteacheropd2026}, both of which use the teacher's internal outputs.
We consider teachers released by other teams or built on other model families, and therefore access the teacher only as a black box that returns a physical chunk $\mathbf a^T\sim\pi_T(\cdot\mid o)$ of length $H_T$, which may differ from the student's chunk length $H_S$.
We assume that both policies receive compatible observations, command the same environment-level controller, and that the teacher can be queried at any visited state.
No demonstrations of the target tasks are used; to preserve the student's existing skills, we use a set $\mathcal D_G$ of general-skill demonstrations from other tasks (\cref{sec:rehearsal}).

\subsection{Action coordinates and velocity matching}
\label{sec:velocity}

When the teacher is also a flow-matching model, a natural choice of $\ell$ in \cref{eq:opd} is to match the teacher's velocity field along the student's own integration path~\cite{multiteacheropd2026},
\begin{equation}
\mathcal L_{\mathrm{vel}}(\theta)=\mathbb E_{o,\tau,\mathbf x}\big\|v_\theta(\mathbf x,\tau,o)-u(\mathbf x,\tau,o)\big\|^2,
\label{eq:vel}
\end{equation}
where $o\sim\rho$, $\mathbf x$ lies on the student's integration path, and $u$ is the teacher's velocity field, either used directly ($u=v_T$) or transformed into the student's coordinates.
This objective compares the two models inside their normalized action spaces, and we now show that these spaces are coordinate systems that generally differ between models.

\paragraph{Normalization defines the coordinates.}
The normalization map $A$ is per-dimension affine and fixed by dataset statistics,
\begin{equation}
A(\mathbf a)=D(\mathbf a-b),\qquad D=\mathrm{diag}(s_1,\dots,s_d),
\label{eq:norm}
\end{equation}
with quantile statistics $s_i=2/(q_{99,i}-q_{01,i})$, $b_i=(q_{01,i}+q_{99,i})/2$, or z-score statistics $s_i=1/\sigma_i$, $b_i=\mu_i$.
A teacher and a student carry their own maps $A_T$ and $A_S$, and their normalized spaces are related by
\begin{equation}
\tilde{\mathbf a}_S=M\tilde{\mathbf a}_T+c,\qquad M=D_SD_T^{-1},\quad c=D_S(b_T-b_S),
\label{eq:cross}
\end{equation}
where $M=I$ and $c=0$ only when both models use identical statistics.
\Cref{tab:distortion} shows that this is not the case even for two public $\pi_{0.5}$ checkpoints on the same benchmark: the RLinf checkpoint normalizes the raw actions with statistics computed on action--state differences, which compresses the rotation dimensions by up to $14.7\times$ and shifts their centers.

\begin{table}[t]
\centering\small
\caption{Coordinate mismatch between the official and the RLinf $\pi_{0.5}$ LIBERO statistics: per-dimension ratio of the RLinf to the official quantile range $q_{99}-q_{01}$. Values above 1 mean that the RLinf normalization compresses that dimension.}
\label{tab:distortion}
\setlength{\tabcolsep}{4pt}
\begin{tabular}{lccccccc}
\toprule
 & $x$ & $y$ & $z$ & $r_x$ & $r_y$ & $r_z$ & grip \\
\midrule
Range ratio & 1.03 & 1.17 & 1.51 & 7.13 & 14.65 & 3.42 & 1.00 \\
\bottomrule
\end{tabular}
\end{table}

\paragraph{Where the representation enters.}
Velocity matching depends on how both models represent actions at three levels.
First, the same physical action corresponds to different regression targets $A(\mathbf a)$ in \cref{eq:fm}, related by \cref{eq:cross}; matching $u=v_T$ directly therefore makes the student generate the teacher's normalized actions and execute $A_S^{-1}(A_T(\mathbf a))$, which differs from $\mathbf a$ unless $A_S=A_T$.
Second, a velocity field is defined relative to isotropic Gaussian noise in the model's own normalized space, and \cref{eq:cross} turns isotropic noise in teacher coordinates into noise with covariance $MM^\top$ in student coordinates, so an affine transfer of the teacher's field implies a different noising process from the student's unless $M=I$; for example, mapping the teacher's flow pointwise starts it from $\mathcal N(0,MM^\top)$. A time-dependent transport could reconcile both endpoints, but it must be derived for each pair of statistics and flow-time parameterizations and still requires the teacher's velocity field.
Third, chunk length, action dimensionality and flow-time parameterization are also part of the representation and must match for \cref{eq:vel} to be defined, and a policy that predicts discretized action tokens, such as the RLinf variant of OpenVLA-OFT~\cite{kim2025oft,rlinf2025}, has no velocity field at all.

\paragraph{Consequences for velocity matching.}
Without an adapter, velocity distillation succeeds on no task under the statistics of \cref{tab:distortion}, and with a static affine adapter, which removes only the first level, its success still drops from 67.9\% with shared statistics to 57.2\%, whereas our method changes only from 91.9\% to 87.9\% (\cref{sec:coord}); the third level further excludes teachers that differ in chunk length or flow-time parameterization or have no velocity field.

\subsection{Physical-action distillation}
\label{sec:pad}

\method avoids all three levels of dependence by supervising the student with the one quantity that any two policies acting in the same environment share: the physical actions they execute.

\paragraph{Physical-action labels.}
At a visited state $o$, the teacher is queried as a black box and returns a physical chunk $\mathbf a^T\sim\pi_T(\cdot\mid o)$.
Teacher and student act in the same environment, so their physical actions share its action space; if $H_T\geq H_S$ we keep the first $H_S$ steps of the teacher's chunk, and otherwise the student executes $H_T$ steps per chunk during distillation and its loss is restricted to them.
The aligned chunk is then encoded with the student's own map $A_S$, and the student is trained with its native objective,
\begin{equation}
\mathcal L_{\mathrm{PAD}}(\theta)=\mathbb E_{o\sim\rho_{\mathrm{mix}}}\,\mathbb E_{\mathbf a^T\sim\pi_T(\cdot\mid o)}\,\mathcal L_{\mathrm{FM}}(\theta;o,\mathbf a^T),
\label{eq:loss}
\end{equation}
where $\mathcal L_{\mathrm{FM}}$ is \cref{eq:fm} with $A=A_S$ and $\rho_{\mathrm{mix}}$ is the state distribution of the mixed rollouts in \cref{sec:rollouts}.
The student is thus trained exactly as on demonstrations, with labels from the teacher at the visited states, and since the label never passes through the teacher's normalization, velocity field or chunk format, none of the three levels in \cref{sec:velocity} arises.

\paragraph{Coordinate invariance.}
Unlike \cref{eq:vel}, the optimum of \cref{eq:loss} does not depend on the coordinates in which the student models its actions.
For an expressive student family, flow matching on the targets $A(\mathbf a^T)$ learns the velocity field that transports $\mathcal N(0,I)$ to $A_\#\pi_T(\cdot\mid o)$~\cite{lipman2023flow}, and decoding with $A^{-1}$ recovers $\pi_T(\cdot\mid o)$ for every invertible affine map $A$.
Likewise, $\mathrm{KL}(\pi_T\,\|\,\pi_\theta)$ is unchanged by a shared bijection, so the fit is the same in physical and in normalized coordinates, no adapter is needed, and the student keeps its prior $\mathcal N(0,I)$ in its own coordinates.
This invariance holds at the optimum of the objective; in practice, a finite-capacity student still models actions in its own coordinates, so ill-conditioned statistics make the student itself harder to train, regardless of the distillation method (\cref{sec:coord}).

\paragraph{What the teacher must provide.}
\Cref{eq:loss} only requires samples of the teacher's physical actions, not its normalization statistics, velocity field, noise, parameters, critic or training data, so the teacher may differ in statistics, chunk length or model family, or have no velocity field (\cref{sec:velocity}).
A deterministic teacher, \eg, with greedy decoding, is the special case in which $\pi_T(\cdot\mid o)$ is a point mass.

\paragraph{Relation to endpoint regression.}
An alternative action-level objective regresses the student's solver output onto the teacher's from shared noise, $\|F_\theta(\epsilon, o) - F_T(\epsilon, o)\|^2$, which Multi-Teacher OPD finds inferior to velocity matching~\cite{multiteacheropd2026}.
It requires control over the teacher's sampler and a shared chunk shape and fits one deterministic coupling of noise and action, whereas \cref{eq:loss} fits the student's distribution to the teacher's samples without shared noise.

\subsection{Mixed teacher--student rollouts}
\label{sec:rollouts}

\Cref{eq:loss} labels every visited state with the teacher, so it remains to choose which policy acts during training, \ie, the state distribution $\rho_{\mathrm{mix}}$.

\paragraph{Mixture policy.}
Following the mixed rollouts of \cref{sec:prelim}, the environment is driven by a chunk-level mixture of the two policies,
\begin{equation}
\pi_\beta(\cdot\mid o)=\beta\,\pi_T(\cdot\mid o)+(1-\beta)\,\pi_\theta(\cdot\mid o),
\label{eq:mix}
\end{equation}
implemented by a Bernoulli$(\beta)$ draw before each action chunk that decides whether the teacher's or the student's chunk is executed.
In both cases the teacher is queried at the current state and its chunk is stored as the label, so $\beta$ changes only which states are visited, not how they are labeled.
$\beta{=}0$ gives fully on-policy rollouts, and $\beta{=}1$ collects states only from teacher rollouts.

\paragraph{Choosing $\beta$.}
Teacher-only rollouts label only the states the teacher visits, so the student's own errors or a shift of the test scenes take it to states it was never trained on~\cite{ross2011dagger}, whereas on-policy rollouts let a weak student spend most labels early in training on states far from the task, where the teacher's labels may be of little use.
Mixing the two keeps rollouts near task-relevant states while still exposing the student's own deviations, such as a teacher chunk executed after a student error; since which end matters more depends on the setting (\cref{sec:abl}), we use $\beta$ schedules that decay over training and choose among them for each setting.

\subsection{Retaining general skills}
\label{sec:rehearsal}

Fine-tuning on the target tasks alone can erode the student's skills on other tasks.
Similar to InstructGPT~\cite{ouyang2022instructgpt}, which adds a language-modeling loss on pretraining data to its RL objective, we retain these skills by adding the same flow-matching loss on the general-skill demonstrations $\mathcal D_G$,
\begin{equation}
\mathcal L(\theta)=\mathcal L_{\mathrm{PAD}}(\theta)+\lambda\,\mathbb E_{(o,\mathbf a)\sim\mathcal D_G}\mathcal L_{\mathrm{FM}}(\theta;o,\mathbf a),
\label{eq:total}
\end{equation}
a form of experience replay~\cite{rolnick2019replay} that needs no access to the teacher and no demonstrations of the target tasks.
The two terms are averaged over separate batches, one drawn from the labeled states and one from $\mathcal D_G$, and $\lambda$ sets their relative weight.
Each epoch thus collects rollouts with \cref{eq:mix}, labels every visited state with the teacher, adds the labeled states to a buffer that keeps all epochs, and updates the student with \cref{eq:total}; pseudocode is given in the supplement.


\section{Experiments}
\label{sec:exp}

\begin{table*}[t]
\centering
\small
\setlength{\tabcolsep}{3.6pt}
\definecolor{gainup}{rgb}{0.10,0.55,0.20}
\definecolor{gaindn}{rgb}{0.80,0.15,0.15}
\newcommand{\gain}[2]{\begin{tabular}[t]{@{}c@{}}#1\\[-1pt]{\scriptsize\textcolor{gainup}{(#2)}}\end{tabular}}
\newcommand{\gaindn}[2]{\begin{tabular}[t]{@{}c@{}}#1\\[-1pt]{\scriptsize\textcolor{gaindn}{(#2)}}\end{tabular}}
\caption{\textbf{Distillation from heterogeneous teachers.} Success rates (\%) on LIBERO-Long (L10) and averaged over LIBERO-Spatial/Object/Goal (S/O/G); $^{\ast}$vanilla and $^{\dagger}$open-source student (\cref{sec:setup}). $\times$: velocity matching does not apply (\cref{sec:velocity}). Parentheses: improvement over velocity OPD.}
\label{tab:main}
\begin{tabular}{@{}l cc cc cc cc cc cc@{}}
\toprule
& \multicolumn{4}{c}{Shared} & \multicolumn{2}{c}{Different} & \multicolumn{2}{c}{Different} & \multicolumn{2}{c}{Different} & \multicolumn{2}{c}{No velocity} \\
& \multicolumn{4}{c}{coordinates} & \multicolumn{2}{c}{coordinates} & \multicolumn{2}{c}{chunk length} & \multicolumn{2}{c}{architecture} & \multicolumn{2}{c}{field} \\
\cmidrule(lr){2-5}\cmidrule(lr){6-7}\cmidrule(lr){8-9}\cmidrule(lr){10-11}\cmidrule(l){12-13}
Teacher model & \multicolumn{2}{c}{$\pi_{0.5}$} & \multicolumn{2}{c}{$\pi_{0.5}$\,+\,PPO} & \multicolumn{2}{c}{$\pi_{0.5}$} & \multicolumn{2}{c}{$\pi_0$} & \multicolumn{2}{c}{GR00T N1.5} & \multicolumn{2}{c}{OpenVLA-OFT} \\
Student model & \multicolumn{2}{c}{$\pi_{0.5}^{\ast}$} & \multicolumn{2}{c}{$\pi_{0.5}^{\dagger}$}
& \multicolumn{2}{c}{$\pi_{0.5}^{\dagger}$} & \multicolumn{2}{c}{$\pi_{0.5}^{\ast}$} & \multicolumn{2}{c}{$\pi_{0.5}^{\ast}$} & \multicolumn{2}{c}{$\pi_{0.5}^{\ast}$} \\
\cmidrule(lr){2-3}\cmidrule(lr){4-5}\cmidrule(lr){6-7}\cmidrule(lr){8-9}\cmidrule(lr){10-11}\cmidrule(l){12-13}
Benchmark & L10 & S/O/G & L10 & S/O/G & L10 & S/O/G & L10 & S/O/G & L10 & S/O/G & L10 & S/O/G \\
\midrule
Teacher & 93.8 & & 81.2 & & 93.8 & & 84.8 & & 87.4 & & 85.2 & \\
Initial student & 0.2 & 98.1 & 44.0 & 85.4 & 44.0 & 85.4 & 0.2 & 98.1 & 0.2 & 98.1 & 0.2 & 98.1 \\
\midrule
Velocity OPD & 67.9 & 98.6 & 66.0 & 67.4 & 43.9 & 83.5 & $\times$ & $\times$ & $\times$ & $\times$ & $\times$ & $\times$ \\
\method & \gain{\textbf{91.9}}{+24.0} & \gaindn{98.4}{$-$0.2} & \gain{\textbf{77.3}}{+11.3} & \gain{86.3}{+18.9} & \gain{\textbf{90.4}}{+46.5} & \gain{86.8}{+3.3} & \textbf{74.4} & 97.8 & \textbf{87.2} & 97.8 & \textbf{71.9} & 97.5 \\
\bottomrule
\end{tabular}
\end{table*}

\subsection{Benchmarks and protocol}
\label{sec:setup}

\paragraph{Benchmarks.}
We evaluate on LIBERO~\cite{liu2023libero}, a simulated tabletop manipulation benchmark with a Franka arm, third-person and wrist cameras and 7-d end-effector actions, consisting of four suites of ten tasks each.
LIBERO-Spatial, LIBERO-Object and LIBERO-Goal (S/O/G) vary the spatial layout, the objects and the goals of short tasks, while LIBERO-Long (L10) chains two or more subtasks per task and is the hardest suite.
We use L10 as the target suite and S/O/G to measure the retention of general skills; the S/O/G demonstrations form the general-skill demonstrations $\mathcal D_G$ of \cref{eq:total}, and no L10 demonstration is used. As in RL fine-tuning on LIBERO~\cite{rlinf2025}, all methods are distilled through rollouts in the L10 environments.
To evaluate generalization, we also use LIBERO-Plus~\cite{liberoplus2025}, which perturbs L10 instances along camera viewpoint, robot initial state, language, lighting, background, sensor noise and object layout; we split them by instance id into 2015 training instances for distillation and 504 held-out instances, each evaluated once.

\paragraph{Students.}
We use two generalist $\pi_{0.5}$ students that perform well on S/O/G but not on L10, one controlled and one realistic.
The vanilla student is $\pi_{0.5}$ base fine-tuned on the S/O/G demonstrations only, with the normalization statistics of the official $\pi_{0.5}$ teacher, so it shares the teacher's coordinates and solves S/O/G (98.2/98.8/97.2\%) but not L10 (0.2\%), and the teacher provides the only L10 supervision.
The open-source student is the RLinf $\pi_{0.5}$ LIBERO checkpoint~\cite{rlinf2025}, used as is (44.0\% on L10 and 75.0/94.6/86.6\% on S/O/G); we control neither its training data nor its normalization, whose statistics produce the coordinate mismatch of \cref{tab:distortion}, the common case when student and teacher are trained by different groups.

\paragraph{Teachers.}
The teachers serve as specialists for the target suite and differ in model family, action representation and training: the official $\pi_{0.5}$ (93.8\% on L10) and $\pi_0$ (84.8\%) LIBERO checkpoints~\cite{intelligence2025pi05,black2024pi0}, GR00T N1.5 fine-tuned on LIBERO (87.4\%)~\cite{nvidia2025gr00t}, a PPO-refined $\pi_{0.5}$ from RLinf (81.2\%) that shares the open-source student's coordinates, and the RLinf variant of OpenVLA-OFT~\cite{kim2025oft} refined with GRPO (85.2\%), which, unlike the original OpenVLA-OFT, predicts discretized action tokens in 8-step chunks and has no velocity field.
On LIBERO-Plus, the teacher is a $\pi_{0.5}$ fine-tuned on LIBERO-Plus~\cite{sun2026vladrop} (72.4\% on the held-out instances) and the student is the open-source student (12.7\%).
All teachers are queried as black boxes that return physical action chunks.

\paragraph{Baseline.}
We compare with velocity OPD~\cite{multiteacheropd2026}: only the student acts, and the teacher's velocity is evaluated along the student's own denoising trajectory, mapped into the student's coordinates with the static affine bridge of \cref{sec:velocity} when the coordinates differ.
Because its original recipe takes only one update per epoch, we use 24 updates per epoch for all reported results, which raises L10 of the open-source student from 32.4 to 43.9; further increasing it to 72, more than \method takes, does not close the gap.

\paragraph{Evaluation protocol.}
We report success rates with the fixed initial states of LIBERO, a 480-step limit and 10-step action chunks.
Full-500 evaluates 50 episodes for each task of a suite.
As is common on LIBERO, L10 and S/O/G are reported at epoch 40.
We report the mean over training seeds; the ablations in \cref{tab:retention} are single runs.

\subsection{Implementation details}
\label{sec:detail}

All students share the same hyperparameters for every teacher except the rollout schedule $\beta$, for which \cref{tab:main} reports the best schedule in \cref{fig:rollout}.
Each epoch rolls out 32 parallel environments for 480 steps, querying the teacher before every executed action chunk (at most $32{\times}480/H$ queries per epoch for $H$-step executed chunks), followed by 64 updates of all student parameters, each on 64 labeled states from the buffer, which keeps all epochs, and 16 samples from $\mathcal D_G$ ($\lambda{=}1$, AdamW, learning rate $3{\times}10^{-5}$ with cosine decay, weight decay $0.01$, gradient clipping at $1$).
Teacher chunks are aligned to the student's horizon (\cref{sec:pad}).
Training runs for 40 epochs, about 4 hours on one node with 8 H100 GPUs and about $6{\times}10^4$ teacher queries.
Velocity OPD uses the same environments, epochs, optimizer and $\mathcal D_G$ without a buffer.

\begin{figure*}[t]
\centering
\includegraphics[width=\linewidth]{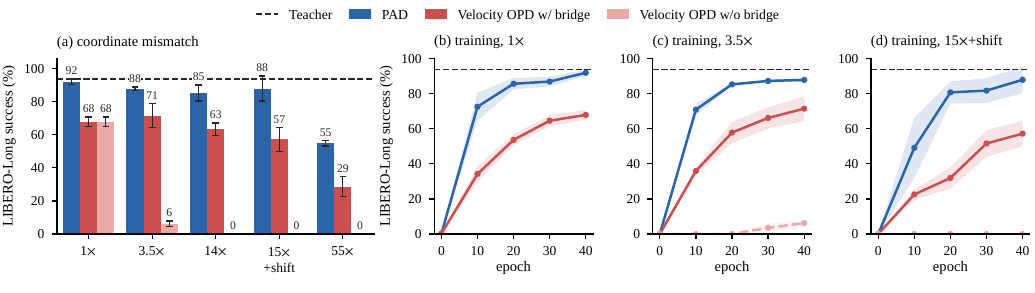}
\caption{Controlled coordinate mismatch. (a) LIBERO-Long success for each coordinate mismatch between student and teacher; (b--d) LIBERO-Long success during training. Mean and standard deviation over three seeds.}
\label{fig:coord}
\end{figure*}

\subsection{Comparison}
\label{sec:main}

\paragraph{Teachers with shared coordinates.}
In \cref{tab:main}, each teacher is distilled into a student with low L10 success ($0.2$ for the vanilla and $44.0$ for the open-source student).
We first consider teachers that share the student's coordinates, the most favorable case for velocity matching, which then needs no bridge.
Even in this case, \method outperforms velocity OPD, $91.9$ \vs $67.9$ with the $\pi_{0.5}$ teacher and $77.3$ \vs $66.0$ with the PPO teacher.

\paragraph{Teachers with different coordinates.}
When the student's coordinates differ from the teacher's, velocity OPD cannot be applied directly: without the bridge, it reaches $0.0$ on L10 with a student that uses the open-source statistics (\cref{sec:abl}). With the bridge, it reaches $43.9$, no better than the initial $44.0$, although the same bridge lifts a student without L10 skills to $57.2$ (\cref{fig:coord}). We attribute this mainly to the coordinate dependence of \cref{sec:velocity}: in the teacher's coordinates, the bridge stretches the student's noise by up to $14.7\times$ (\cref{tab:distortion}), so the teacher is queried far from its training distribution and its targets are not accurate enough to improve a student that already reaches $44.0$. \method avoids this, since its labels are physical actions encoded in the student's own coordinates, and reaches $90.4$.

\paragraph{Teachers with different architectures.}
\method applies with only chunk alignment to GR00T, which differs from the student in architecture, flow parameterization, chunk length and normalization, and to OpenVLA-OFT, which has no velocity field.
With GR00T, \method reaches $87.2$ against the teacher's $87.4$, and with the other teachers it recovers $88$--$98\%$ of the teacher's L10 success, except OpenVLA-OFT, the hardest teacher, at $84\%$ (\cref{sec:abl}).

\paragraph{Retention of general skills.}
\method keeps S/O/G at the initial level of the student for every teacher, within $0.6$ points for the vanilla student and at $86.3$ and $86.8$ \vs $85.4$ for the open-source student.
Velocity OPD retains S/O/G with the vanilla student, but with the PPO teacher it lowers S/O/G from $85.4$ to $67.4$.

\subsection{Comprehensive analysis}
\label{sec:abl}

\paragraph{Effect of action coordinates.}
\label{sec:coord}
To verify that velocity matching depends on the action coordinates while \method does not, we fine-tune five students in the same way as the vanilla student, changing only their normalization statistics.
Each is named by its largest per-dimension scale ratio to the teacher's coordinates: $1\times$ uses the teacher's statistics, and $15\times$\,+\,shift uses those of the public RLinf checkpoint, the real mismatch of the open-source student, which also includes a shift in one rotation dimension.
The other three are constructed from per-dimension z-scores ($3.5\times$), shrunk by factors of 4 ($14\times$) and 16 ($55\times$).
Each student is distilled with \method and with velocity OPD, either naive or through the static affine bridge of \cref{sec:velocity} (identical at $1\times$).

As soon as the coordinates differ, naive velocity matching fails (at most $6.2\%$ on L10, \cref{fig:coord}), since the teacher's velocity is the wrong target in the student's coordinates.
The bridge removes this error, but its success still decreases as the mismatch grows ($71.4$ at $3.5\times$, $57.2$ at the real $15\times$\,+\,shift and $28.5$ at $55\times$), consistent with \cref{sec:velocity}: the static bridge does not correct the rescaled, anisotropic or shifted noise, so the teacher is queried at noisy actions far from those it was trained on.

In contrast, \method stays at $85.1$--$91.9$ up to $15\times$\,+\,shift, since its labels are physical actions that each student encodes with its own map (\cref{sec:pad}); it drops only at $55\times$ ($54.7$), where one standard deviation of the actions spans 16 normalized units while the flow noise remains $\mathcal N(0,I)$.

\begin{figure}[t]
\centering
\includegraphics[width=\linewidth]{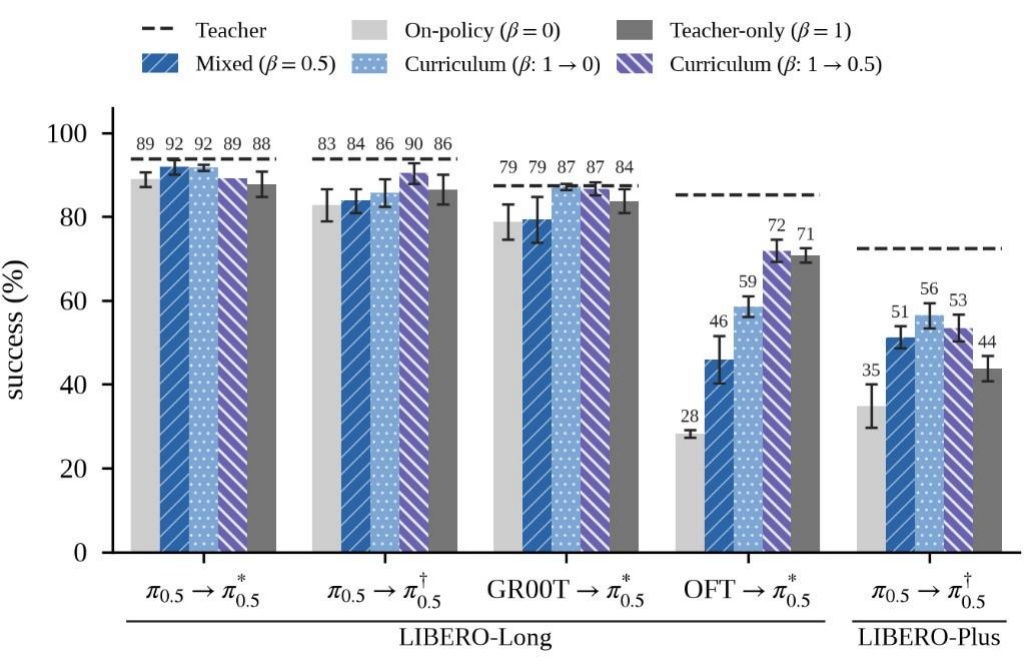}
\caption{Rollout policy. Success on LIBERO-Long and on the 504 held-out LIBERO-Plus instances; mean and one standard deviation over three seeds. $^{\ast}$vanilla and $^{\dagger}$open-source student.}
\label{fig:rollout}
\end{figure}

\paragraph{Choice of $\beta$ across settings.}
\Cref{fig:rollout} compares the rollout policies of \cref{sec:rollouts}; since the teacher labels every visited state, they differ only in which states the student learns from.
Teacher-only rollouts ($\beta{=}1$), the simplest black-box variant, already outperform velocity OPD ($87.8$ \vs $67.9$ and $86.5$ \vs $43.9$ on L10, $43.8$ \vs $10.5$ on LIBERO-Plus), and the schedule adds a further $1.1$--$4.1$ points on L10 and $12.6$ on LIBERO-Plus.
On-policy rollouts suffer when the student starts far from the teacher, which is then queried at states where it acts poorly (OpenVLA-OFT: $28.2$ with $\beta{=}0$ \vs $70.8$ with $\beta{=}1$), whereas teacher-only rollouts never expose the student's own deviations, which matters under held-out perturbations (LIBERO-Plus: $34.8$ and $43.8$ \vs $51.3$--$56.4$ for the mixed schedule and the curricula).
Curricula that start from teacher rollouts and gradually hand control to the student combine both effects and are among the best in every setting: $\beta\colon 1{\to}0$ reaches $87.2$ with GR00T N1.5 and $56.4$ on LIBERO-Plus, and $\beta\colon 1{\to}0.5$ reaches $90.4$ with the open-source student and $71.9$ with OpenVLA-OFT.

\begin{table}[t]
\centering
\small
\setlength{\tabcolsep}{3.5pt}
\caption{Ablation study for retaining general skills and for the components of \method. Ablation rows use a single training run (seed 42) evaluated at epoch 40; the \method rows are those of \cref{tab:main}.}
\label{tab:retention}
\begin{tabular}{@{}lccccc@{}}
\toprule
Method & L10 & Spatial & Object & Goal & S/O/G \\
\midrule
\multicolumn{6}{@{}l}{\emph{Open-source student}} \\
Initial student & 44.0 & 75.0 & 94.6 & 86.6 & 85.4 \\
\method w/o rehearsal & 89.8 & 69.4 & 92.4 & 63.8 & 75.2 \\
\quad + weight interp.\ ($\alpha{=}0.5$) & 78.2 & 76.4 & 95.4 & 74.8 & 82.2 \\
\method w/ self-distill.\ on $\mathcal{D}_G$ & \textbf{91.2} & 71.6 & 96.6 & 82.6 & 83.6 \\
\method w/ frozen backbone & 21.4 & 71.4 & 68.2 & 51.4 & 63.7 \\
\method w/o teacher (rehearsal) & 37.0 & 88.4 & 84.0 & 87.2 & 86.5 \\
\method & 90.4 & 91.8 & 90.6 & 78.0 & \textbf{86.8} \\
\midrule
\multicolumn{6}{@{}l}{\emph{Vanilla student}} \\
Initial student & 0.2 & 98.2 & 98.8 & 97.2 & 98.1 \\
\method w/o rehearsal & 89.2 & 97.8 & 97.4 & 95.4 & 96.9 \\
\method & \textbf{91.9} & 98.3 & 98.8 & 98.1 & \textbf{98.4} \\
\bottomrule
\end{tabular}
\end{table}

\paragraph{Retaining general skills.}
\Cref{tab:retention} compares ways of keeping the skills on Spatial, Object and Goal (S/O/G).
Without rehearsal, the open-source student still learns L10 but its S/O/G drops from $85.4$ to $75.2$, whereas rehearsal on $\mathcal D_G$ keeps L10 at $90.4$ and S/O/G at $86.8$, slightly above the initial $85.4$; the vanilla student forgets little in either case.
Self-distillation on $\mathcal D_G$~\cite{repair2026} reaches a similar L10 but retains less, and interpolating with the initial weights~\cite{wortsman2022robust} recovers part of S/O/G at the cost of L10.

\paragraph{Flow-matching loss vs.\ regression loss.}
A regression loss that backpropagates the action error through all denoising steps (\cref{tab:objective}) stays below velocity matching within the OPD pipeline, with student-only rollouts and shared noise ($60.0$ \vs $67.9$), but is comparable to the flow-matching loss within \method ($90.8$ \vs $91.9$), so the choice between these two action-level losses matters little within \method.
We keep the flow-matching loss, which shares one objective with rehearsal (\cref{eq:total}) and avoids backpropagating through the ODE solver.

\paragraph{Freezing the backbone.}
Freezing the vision-language backbone lowers L10 and S/O/G to $21.4$ and $63.7$, below the initial student, and training only with rehearsal lowers L10 to $37.0$ (\cref{tab:retention}), so the gain on L10 comes from the teacher rather than from continued fine-tuning.

\begin{table}[t]
\centering
\small
\setlength{\tabcolsep}{4pt}
\caption{Ablation study for the distillation loss on the vanilla student.}
\label{tab:objective}
\begin{tabular}{@{}lllc@{}}
\toprule
Pipeline & Signal & Loss & L10 \\
\midrule
\multicolumn{3}{@{}l}{Initial} & 0.2 \\
\midrule
OPD & Velocity & Velocity matching & 67.9 \\
OPD & Action & Regression (shared noise) & 60.0 \\
\midrule
\method & Action & Regression & 90.8 \\
\method & Action & Flow matching & \textbf{91.9} \\
\bottomrule
\end{tabular}
\end{table}
\section{Conclusion}
We presented \method, which distills a black-box teacher into a flow-matching student through the teacher's physical actions, without access to its architecture, velocity field or action coordinates. On LIBERO, it outperforms the evaluated velocity OPD configurations whether or not the teacher shares the student's coordinates, applies to GR00T N1.5 and OpenVLA-OFT, and, combined with rehearsal, preserves the student's skills on other suites.

\paragraph{Limitations.} \method assumes that teacher and student command the same controller and that the teacher can be queried at visited states, and our experiments are in simulation. Extending it to real robots, to students beyond flow-matching VLAs, such as autoregressive or world-model-based policies, and to multiple teachers is left for future work.

\newpage

\section*{Supplementary Materials}



\section{Overview}
\label{sec:supp_overview}
This document provides supplementary material for the main paper.
All results are Full-500 success rates (\%).
The learning-rate, rehearsal-weight, training-progress, velocity-target and per-task results (\cref{sec:supp_hparams,sec:supp_lambda,sec:supp_curves,sec:supp_velpad,sec:supp_pertask}) use the runs and protocol of Tab.~2 of the main paper, with the mixed schedule for \method and 24 updates per epoch for velocity OPD; \cref{sec:supp_velupd} varies the updates per epoch of velocity OPD on both students.
\begin{itemize}
\item \cref{sec:supp_impl} gives the pseudocode of \method and its training hyperparameters.
\item \cref{sec:supp_ablations} reports additional ablations: learning rate (\cref{sec:supp_hparams}), rehearsal weight (\cref{sec:supp_lambda}), training progress (\cref{sec:supp_curves}), updates per epoch of velocity OPD (\cref{sec:supp_velupd}), and velocity targets within the \method pipeline (\cref{sec:supp_velpad}).
\item \cref{sec:supp_pertask} breaks down LIBERO-Long success by task.
\item \cref{sec:supp_plus} compares \method with velocity OPD on LIBERO-Plus by perturbation dimension.
\end{itemize}

\section{Implementation Details}
\label{sec:supp_impl}

\subsection{Pseudocode}
\label{sec:supp_pseudo}
\cref{alg:supp_pad} summarizes \method.
The teacher is queried once per executed chunk regardless of which policy acts, and the buffer keeps the labeled states of all epochs.

\begin{algorithm}[h]
\caption{Physical-Action Distillation (\method)}
\label{alg:supp_pad}
\small
\begin{algorithmic}[1]
\Require student $\pi_\theta$ with normalization map $A_S$ and chunk length $H_S$; black-box teacher $\pi_T$ with chunk length $H_T$; general-skill demonstrations $\mathcal D_G$; schedule $\beta_e$; weight $\lambda$
\State $\mathcal B\gets\emptyset$; \quad $H\gets\min(H_S,H_T)$ \Comment{executed chunk length}
\For{epoch $e=1,\dots,E$}
  \For{each turn $k$ in each parallel environment} \Comment{rollout, Eq.~(7)}
    \State $\mathbf a^T_k\sim\pi_T(\cdot\mid o_k)$, \quad $\mathbf a^S_k\sim\pi_\theta(\cdot\mid o_k)$ \Comment{physical chunks}
    \State $\mathcal B\gets\mathcal B\cup\{(o_k,\mathbf a^T_{k,1:H})\}$ \Comment{teacher label only}
    \State $z_k\sim\mathrm{Bernoulli}(\beta_e)$
    \State execute the first $H$ steps of $\mathbf a^T_k$ if $z_k=1$, otherwise of $\mathbf a^S_k$
  \EndFor
  \For{$j=1,\dots,K$} \Comment{training, Eq.~(8)}
    \State sample a batch $\{(o,\mathbf a^T)\}\sim\mathcal B$ and a batch $\{(o',\mathbf a')\}\sim\mathcal D_G$
    \State $\mathcal L\gets\mathcal L_{\mathrm{FM}}(\theta;o,\mathbf a^T)+\lambda\,\mathcal L_{\mathrm{FM}}(\theta;o',\mathbf a')$ \Comment{Eq.~(1) with $A=A_S$}
    \State $\theta\gets\theta-\eta\nabla_\theta\mathcal L$
  \EndFor
\EndFor
\end{algorithmic}
\end{algorithm}

\begin{table}[h]
\centering\footnotesize
\caption{Hyperparameters of \method on LIBERO with the $\pi_{0.5}$ teacher and the vanilla student.}
\label{tab:supp_hyper}
\setlength{\tabcolsep}{4pt}
\begin{tabular}{ll}
\toprule
Configuration & Value \\
\midrule
Student & $\pi_{0.5}$ fine-tuned on $\mathcal D_G$ \\
Teacher & official $\pi_{0.5}$ (frozen) \\
Trainable parameters & all \\
\midrule
Parallel environments & 32 \\
Env.\ steps per epoch & 480 \\
Executed chunk length $H$ & 10 \\
Teacher queries per epoch & 1536 \\
Rollout schedule $\beta_e$ & per setting (Fig.~4) \\
Replay buffer & all epochs \\
Epochs $E$ & 40 \\
\midrule
Updates per epoch $K$ & 64 \\
Batch size ($\mathcal B$ / $\mathcal D_G$) & 64 / 16 \\
Rehearsal weight $\lambda$ & 1 \\
$\mathcal D_G$ & 1314 episodes, 30 tasks \\
Optimizer & AdamW \\
Adam betas / $\epsilon$ & $(0.9, 0.95)$ / $10^{-8}$ \\
Learning rate & $3\times10^{-5}$ \\
Warm-up steps & 100 \\
Weight decay & 0.01 \\
Gradient clipping & 1.0 \\
\midrule
GPUs & 8$\times$H100 (4 train / 4 rollout) \\
Training time & 4 h \\
\midrule
Eval.\ episodes per task & 50 \\
Eval.\ step limit & 480 \\
\bottomrule
\end{tabular}
\end{table}

\subsection{Training Details}
\label{sec:supp_train}
\cref{tab:supp_hyper} lists the hyperparameters of \method on LIBERO, shared by all experiments unless stated otherwise.
Velocity OPD uses the same environments, epochs, optimizer and $\mathcal D_G$ without a buffer and takes 24 updates per epoch as in the main paper.

\section{Additional Ablation Studies}
\label{sec:supp_ablations}
This section complements the ablations of the main paper.
All experiments use the $\pi_{0.5}$ teacher and the vanilla student, and \cref{sec:supp_velupd,sec:supp_velpad} also use the open-source student; all other settings follow \cref{tab:supp_hyper}.

\subsection{Learning Rate}
\label{sec:supp_hparams}
\cref{tab:supp_hparams} varies the learning rate of both methods by about a factor of three around the $3\times10^{-5}$ used in the main paper, with all other settings fixed.
\begin{table}[h]
\centering\small
\caption{Learning rate on the vanilla student with the $\pi_{0.5}$ teacher, Full-500 (\%). \method uses the mixed schedule and velocity OPD 24 updates per epoch, as in Tab.~2 of the main paper; the $3\times10^{-5}$ rows are those of Tab.~2, and the other rows follow the same protocol with two seeds.}
\label{tab:supp_hparams}
\setlength{\tabcolsep}{4pt}
\begin{tabular}{llcc}
\toprule
Method & Learning rate & L10 & S/O/G \\
\midrule
Velocity OPD & $1\times10^{-5}$ & 30.5 & 97.4 \\
             & $3\times10^{-5}$ & 67.9 & \textbf{98.6} \\
             & $1\times10^{-4}$ & 52.9 & 79.5 \\
\midrule
\method & $1\times10^{-5}$ & 69.5 & 96.9 \\
        & $3\times10^{-5}$ & \textbf{91.9} & 98.4 \\
        & $1\times10^{-4}$ & 87.2 & 96.5 \\
\bottomrule
\end{tabular}
\end{table}
\method is higher than velocity OPD on L10 at every learning rate (\cref{tab:supp_hparams}); even at $1\times10^{-5}$ it exceeds the best velocity OPD result over all three rates (69.5\% vs.\ 67.9\%).
For \method, S/O/G stays between 96.5\% and 98.4\% across all rates, whereas velocity OPD at $1\times10^{-4}$ drops to 79.5\% on S/O/G and to 52.9\% on L10.

\subsection{Rehearsal Weight}
\label{sec:supp_lambda}
The rehearsal weight $\lambda$ in Eq.~(8) of the main paper balances the flow-matching loss on the teacher-labeled states against the loss on $\mathcal D_G$.
\cref{tab:supp_lambda} varies it from 0.3 to 3 around the $\lambda=1$ used in the main paper.
\begin{table}[h]
\centering\small
\caption{Rehearsal weight $\lambda$ of \method on the vanilla student with the $\pi_{0.5}$ teacher, Full-500 (\%), with the mixed schedule of Tab.~2 of the main paper; the $\lambda=1$ row is that of Tab.~2, and the other rows follow the same protocol with two seeds.}
\label{tab:supp_lambda}
\setlength{\tabcolsep}{4pt}
\begin{tabular}{lcc}
\toprule
$\lambda$ & L10 & S/O/G \\
\midrule
0.3 & 90.4 & 97.7 \\
1   & 91.9 & \textbf{98.4} \\
3   & \textbf{92.3} & 98.3 \\
\bottomrule
\end{tabular}
\end{table}
From $\lambda=0.3$ to $\lambda=3$, L10 varies by less than 2 points (90.4\% to 92.3\%) and S/O/G by less than 1 point (97.7\% to 98.4\%), so \method is not sensitive to the rehearsal weight (\cref{tab:supp_lambda}), and the main paper uses the equal weighting $\lambda=1$ without tuning.

\subsection{Training Progress}
\label{sec:supp_curves}
\begin{table}[h]
\centering\small
\caption{Success during training on the vanilla student with the $\pi_{0.5}$ teacher, Full-500 (\%), mean over the seeds of Tab.~2. Same runs as Tab.~2 of the main paper (\method with the mixed schedule, velocity OPD with 24 updates per epoch); epoch 0 is the initial student and Final is the result reported in Tab.~2.}
\label{tab:supp_curves}
\setlength{\tabcolsep}{4pt}
\begin{tabular}{llccccc}
\toprule
 & Epoch & 0 & 10 & 20 & 30 & Final \\
\midrule
L10   & Velocity OPD & 0.2 & 34.2 & 53.7 & 64.5 & 67.9 \\
      & \method      & 0.2 & \textbf{72.5} & \textbf{85.6} & \textbf{85.3} & \textbf{91.9} \\
\midrule
S/O/G & Velocity OPD & 98.1 & -- & -- & -- & \textbf{98.6} \\
      & \method      & 98.1 & -- & -- & -- & 98.4 \\
\bottomrule
\end{tabular}
\end{table}
After 10 epochs, \method already exceeds the final L10 success of velocity OPD (72.5\% vs.\ 67.9\%) and stays more than 20 points ahead at every evaluated epoch, while S/O/G remains at the level of the initial student for both methods (\cref{tab:supp_curves}).

\subsection{Updates per Epoch of Velocity OPD}
\label{sec:supp_velupd}
\begin{table}[h]
\centering\small
\caption{Velocity OPD with different numbers of updates per epoch, Full-500 (\%). One update follows Multi-Teacher OPD~\cite{multiteacheropd2026}; the 24-update and \method rows are those of Tab.~2 of the main paper.}
\label{tab:supp_velupd}
\setlength{\tabcolsep}{4pt}
\begin{tabular}{lcccc}
\toprule
 & \multicolumn{2}{c}{Vanilla student} & \multicolumn{2}{c}{Open-source student} \\
\cmidrule(lr){2-3}\cmidrule(lr){4-5}
Updates per epoch & L10 & S/O/G & L10 & S/O/G \\
\midrule
1 (Multi-Teacher OPD) & 0.0  & 97.4 & 25.6 & 69.4 \\
24 (Tab.~2)           & 67.9 & \textbf{98.6} & 43.9 & 83.5 \\
72                    & 77.9 & 98.2 & 46.5 & 83.1 \\
\midrule
\method (64)          & \textbf{91.9} & 98.4 & \textbf{90.4} & \textbf{86.8} \\
\bottomrule
\end{tabular}
\end{table}
The original recipe of velocity OPD~\cite{multiteacheropd2026} takes one update per epoch; we raise it to 24 for all reported results and test up to 72, more than the 64 of \method.
With one update, the vanilla student stays at 0.0\% on L10, and even 72 updates reach only 77.9\%, against 91.9\% for \method (\cref{tab:supp_velupd}).
Velocity OPD is on-policy with respect to the denoising chain: its targets are the teacher's velocities at the student's own intermediate states, which become outdated once the student is updated, so further updates on the same rollout fit outdated targets.
\method instead stores the teacher's physical actions, which do not depend on the student's chain and remain valid in the buffer across epochs; its gain therefore does not come from the number of updates, and \cref{sec:supp_velpad} separates the contributions of the pipeline and the signal.

\subsection{Velocity Targets within the \method Pipeline}
\label{sec:supp_velpad}
\begin{table}[h]
\centering\small
\caption{Velocity targets within the \method pipeline with the $\pi_{0.5}$ teacher, extending Tab.~4 of the main paper, Full-500 (\%). The vanilla student shares the teacher's coordinates and the open-source student does not; the OPD and action rows are those of Tab.~2, and the velocity rows within \method are means over two seeds (L10 of 96.0 and 93.6 with shared coordinates, 6.6 and 9.4 with different coordinates).}
\label{tab:supp_velpad}
\setlength{\tabcolsep}{4pt}
\begin{tabular}{llcccc}
\toprule
 & & \multicolumn{2}{c}{Shared coord.} & \multicolumn{2}{c}{Different coord.} \\
\cmidrule(lr){3-4}\cmidrule(lr){5-6}
Pipeline & Signal & L10 & S/O/G & L10 & S/O/G \\
\midrule
OPD     & Velocity & 67.9 & \textbf{98.6} & 43.9 & 83.5 \\
\method & Velocity & \textbf{94.8} & 98.2 & 8.0 & 44.8 \\
\method & Action   & 91.9 & 98.4 & \textbf{90.4} & \textbf{86.8} \\
\bottomrule
\end{tabular}
\end{table}
To separate the pipeline from the signal, we keep the rollouts, buffer and rehearsal of \method and replace only its loss on the teacher-labeled states by velocity matching at a uniformly drawn step of the student's own denoising chain; for the open-source student, the queried state is mapped into the teacher's coordinates and the teacher's velocity back into the student's through the same affine bridge as velocity OPD.
With shared coordinates, this reaches 94.8\% on L10, against 67.9\% for velocity OPD and 91.9\% for \method with physical actions (\cref{tab:supp_velpad}), so most of the gain over velocity OPD comes from the pipeline.
With different coordinates, it drops to 8.0\%, against 43.9\% and 90.4\%; its velocity loss remains at about 0.03 at the end of training, compared with 0.005 with shared coordinates, so the bridged targets are not fitted even within the \method pipeline.
In our implementation, velocity matching also queries the teacher at every optimization update, which takes about 20\% longer per training epoch (353\,s vs.\ 295\,s); physical-action labels are computed once per executed chunk and make the pipeline applicable to teachers with other coordinates, other architectures or no velocity field (Tab.~2 of the main paper).

\section{Per-Task Results on LIBERO-Long}
\label{sec:supp_pertask}
\begin{table}[h]
\centering\footnotesize
\caption{Per-task LIBERO-Long success on the vanilla student with the $\pi_{0.5}$ teacher, Full-500 (\%), mean over three seeds (150 episodes per task). Same runs and protocol as Tab.~2 of the main paper.}
\label{tab:supp_pertask}
\setlength{\tabcolsep}{3pt}
\begin{tabular}{clcc}
\toprule
\# & Task & Vel.\ OPD & \method \\
\midrule
1  & soup and sauce in basket       & \textbf{98.0} & 95.3 \\
2  & cheese and butter in basket    & 97.3 & \textbf{100.0} \\
3  & stove on, moka pot on stove    & 68.7 & \textbf{93.3} \\
4  & bowl in drawer, close drawer   & \textbf{94.0} & 90.7 \\
5  & mugs on two plates             & 72.0 & \textbf{88.7} \\
6  & book in caddy                  & 46.7 & \textbf{98.0} \\
7  & mug on plate, pudding right    & 81.3 & \textbf{93.3} \\
8  & soup and cheese in basket      & 98.7 & \textbf{100.0} \\
9  & both moka pots on stove        & 8.7  & \textbf{82.0} \\
10 & mug in microwave, close it     & 13.3 & \textbf{77.3} \\
\midrule
   & Mean                           & 67.9 & \textbf{91.9} \\
\bottomrule
\end{tabular}
\end{table}
\method is higher on eight of the ten tasks (\cref{tab:supp_pertask}).
The largest gains are on the tasks where velocity OPD mostly fails: putting both moka pots on the stove (82.0\% vs.\ 8.7\%), the microwave task (77.3\% vs.\ 13.3\%) and placing the book in the caddy (98.0\% vs.\ 46.7\%).
\method is also more consistent across seeds: its per-task success varies by at most 26 points between seeds, compared with up to 68 points for velocity OPD.

\section{LIBERO-Plus}
\label{sec:supp_plus}
LIBERO-Plus~\cite{liberoplus2025} evaluates generalization under perturbations: it perturbs the ten LIBERO-Long tasks along seven dimensions, namely camera viewpoint, robot initial state, language instruction, lighting, background, sensor noise and object layout, and each perturbed task is one instance.
As in the main paper, we split the 2519 LIBERO-Long instances by instance id into 2015 training instances, on which the student is distilled, and 504 held-out instances, each evaluated once.
The teacher is a $\pi_{0.5}$ fine-tuned on LIBERO-Plus and the student is the open-source student.
\cref{tab:supp_plus_cmp} breaks the held-out success of the main paper down by perturbation dimension and compares \method with velocity OPD.

\begin{table}[h]
\centering\footnotesize
\caption{Success (\%) on the 504 held-out LIBERO-Plus instances by perturbation dimension, open-source student with the $\pi_{0.5}$ teacher fine-tuned on LIBERO-Plus. The \method row is the LIBERO-Plus result of Fig.~4, a mean over two seeds, and the All column is the overall success of the main paper. The other columns perturb the camera viewpoint (Cam.), the robot initial state (Robot), the language instruction (Lang.), the lighting (Light), the background and table texture (Backgr.), the camera images with sensor noise (Noise) and the object layout (Layout); the number of instances is in parentheses.}
\label{tab:supp_plus_cmp}
\setlength{\tabcolsep}{2pt}
\begin{tabular}{lcccccccc}
\toprule
 & All & Cam. & Robot & Lang. & Light & Backgr. & Noise & Layout \\
 & (504) & (84) & (155) & (29) & (55) & (58) & (90) & (33) \\
\midrule
Initial student          & 12.7 & 0.0  & 13.5 & 31.0 & 20.0 & 29.3 & 0.0  & 18.2 \\
Velocity OPD             & 10.5 & 7.1  & 9.0  & 10.3 & 16.4 & 19.0 & 7.8  & 9.1 \\
\method                  & \textbf{56.4} & \textbf{57.7} & \textbf{41.0} & \textbf{65.5} & \textbf{60.9} & \textbf{69.0} & \textbf{63.9} & \textbf{68.2} \\
\midrule
Teacher                  & 72.4 & 71.4 & 54.2 & 82.8 & 87.3 & 89.7 & 76.7 & 84.8 \\
\bottomrule
\end{tabular}
\end{table}
\method improves over the initial student and velocity OPD on every perturbation dimension (\cref{tab:supp_plus_cmp}).
The largest gains are under camera-viewpoint changes and sensor noise, where the initial student fails on every instance and \method reaches 57.7\% and 63.9\%.
Velocity OPD stays at the level of the initial student overall (10.5\% vs.\ 12.7\%) and below 20\% in every dimension.
Robot initial-state perturbations are the hardest for both \method (41.0\%) and the teacher (54.2\%).

 

{
    \small
    \bibliographystyle{ieeenat_fullname}
    \bibliography{main}
}


\end{document}